\pdfoutput=1
\documentclass[11pt]{article}
\usepackage[letterpaper,top=0.88in,bottom=0.90in,left=0.90in,right=0.90in]{geometry}
\usepackage[T1]{fontenc}
\usepackage[utf8]{inputenc}
\usepackage{times}
\usepackage{microtype}
\usepackage{amsmath,amssymb}
\usepackage{booktabs,multirow,graphicx,float,placeins}
\usepackage{xcolor}
\usepackage{caption}
\makeatletter
\renewcommand\section{\@startsection{section}{1}{\z@}{-8pt \@plus -2pt \@minus -1pt}{3.5pt \@plus 0.8pt}{\normalfont\large\bfseries}}
\renewcommand\subsection{\@startsection{subsection}{2}{\z@}{-6pt \@plus -1.5pt \@minus -1pt}{2.2pt \@plus 0.6pt}{\normalfont\normalsize\bfseries}}
\makeatother
\AtBeginDocument{\setlength{\abovedisplayskip}{6.5pt plus 1pt minus 1pt}\setlength{\belowdisplayskip}{6.5pt plus 1pt minus 1pt}}

\definecolor{VenueBlue}{HTML}{1E40AF}
\usepackage[colorlinks=true,linkcolor=VenueBlue,citecolor=VenueBlue,urlcolor=VenueBlue]{hyperref}
\newcommand{\venuelink}[2]{{\scriptsize\href{#1}{\textcolor{VenueBlue}{[#2]}}}}
\newcommand{\dgslink}{\venuelink{https://arxiv.org/abs/2309.13101}{CVPR'24}}
\newcommand{\fdgslink}{\venuelink{https://arxiv.org/abs/2310.08528}{CVPR'24}}
\newcommand{\gplink}{\venuelink{https://arxiv.org/abs/2405.19745}{TOG'24}}
\newcommand{\odegslink}{\venuelink{https://arxiv.org/abs/2506.05480}{ICLR'26}}
\newcommand{\gpfdgslink}{\venuelink{https://arxiv.org/abs/2604.02915}{CVPR'26}}

\begin{document}

\begin{center}
\rule{\textwidth}{1.2pt}\par\vspace{0.55em}
{\Large\bfseries PhotoKoopman-ODE: Photometrically Calibrated Dual-Scale\par\vspace{0.15em}
3D Gaussian World Models for Causal Future Forecasting}\par\vspace{0.45em}
\rule{\textwidth}{0.6pt}\par\vspace{0.45em}
{\normalsize Ke Luo \qquad Wei Zhai$^{*}$ \qquad Yang Cao$^{*}$}\par\vspace{0.22em}
{\normalsize University of Science and Technology of China}\par\vspace{0.18em}
{\footnotesize\texttt{luoke@mail.ustc.edu.cn, wzhai056@ustc.edu.cn, forrest@ustc.edu.cn}}\par\vspace{0.18em}
{\small $^{*}$Corresponding authors}\par\vspace{0.32em}
{\small Project Page: \href{https://fateaxs.github.io/PhotoKoopman-ODE/}{\nolinkurl{https://fateaxs.github.io/PhotoKoopman-ODE/}}}
\end{center}
\vspace{0.25em}
\begin{abstract}\noindent\small
Predicting how a dynamic 3D scene moves and appears from novel viewpoints in the future---using only historical video frames---is a central problem for robotic planning, physical simulation, and embodied world models. Most dynamic 3D Gaussian Splatting (3DGS) methods focus on temporal interpolation between observed frames. In causal future forecasting without future supervision, per-particle neural ODEs amplify observation noise at high computational cost, whereas linear extrapolators smooth sharp local articulation or diverge under shifting specular reflections. We present PhotoKoopman-ODE, a dual-scale 3D Gaussian world model that separates scene-wide smooth motion from localized deformation. Its global branch extracts shared motion modes from past trajectories, calibrates them directly against historical RGB images, and evolves them through a spectrally bounded $2\times 2$ Real-Schur Koopman family. Its local branch models localized non-rigid deformation on a sparse foreground control graph via a damped second-order neural ODE and transfers displacements to nearby Gaussians through skinning weights. A lightweight spatial gate learned solely from historical observations then blends both predictions convexly across space and time. Across 22 scenes from four synthetic and real-world benchmarks, PhotoKoopman-ODE achieves the highest 22-scene average (22.70\,dB PSNR, 0.740 SSIM, 0.185 LPIPS; +2.20\,dB over ODE-GS and +1.42\,dB over 4DGaussians), ranks first on D-NeRF (28.59\,dB, 22.4\% lower foreground 3D error), NeRF-DS (20.31\,dB), and HyperNeRF-VRIG (18.20\,dB), and attains the lowest LPIPS on HyperNeRF-Interp (0.296). Separating low-rank global evolution from sparse control-node integration trains the dynamical model in 22.3\,s/scene (489$\times$ faster than ODE-GS on real scenes) and reaches 458.3\,FPS online inference across all 22 scenes (422.1\,FPS on real captures, 334$\times$ faster than ODE-GS and 1.48$\times$ faster than 4DGaussians).
\end{abstract}
\vspace{0.35em}

\section{Introduction}

Predicting how a dynamic 3D scene evolves beyond the last observed frame---while rendering geometrically consistent novel views from arbitrary camera angles---is essential for robotic manipulation, physical simulation, and embodied world modeling~\cite{ha2018worldmodels,hafner2025dreamerv3}. Explicit 3D Gaussian Splatting (3DGS)~\cite{kerbl20233dgs} has enabled fast dynamic reconstruction through deformation networks~\cite{yang2024deformable} \dgslink, 4D feature planes~\cite{wu20244dgaussians} \fdgslink, sparse control-point skinning~\cite{huang2024scgs}, and latent neural ordinary differential equations (ODEs)~\cite{wang2026odegs} \odegslink.

Most dynamic 3DGS benchmarks evaluate \emph{temporal interpolation}~\cite{pumarola2021dnerf,park2021hypernerf,yan2023nerfds}, where training and test frames alternate along the timeline. Under interpolation, a deformation field only blends between neighboring observed frames without learning forward motion laws. Under causal future forecasting---training solely on past frames and predicting unseen future viewpoints---interpolation methods stall past the time boundary, while dynamical forecasting methods face four core challenges:
\begin{enumerate}\setlength{\itemsep}{1.2pt}
\item Balancing local expressiveness and long-horizon stability. Second-order neural ODEs~\cite{chen2018neuralode,yildiz2019ode2vae,wang2026odegs} track fast articulated limbs on synthetic sequences, yet amplify observation noise on handheld real videos~\cite{yan2023nerfds,park2021hypernerf} and accumulate 3D drift. Conversely, spectrally bounded linear Koopman models~\cite{koopman1931hamiltonian,brunton2022koopman,manek2020stable} ensure long-horizon boundedness, yet a single linear form cannot capture sustained inertia, periodic oscillation, and cross-mode coupling together, and global modes alone smooth sharp local articulation.
\item Alignment between 3D trajectories and rendered images. Historical 3D trajectories reconstructed from monocular video carry geometric errors that bias motion models away from observed images, while uniform weighting devotes capacity to occluded interior particles. Calibrating low-dimensional global trajectories directly against past RGB images and weighting primitives by screen-space visual importance preserves visible contours.
\item Mixed motion scales across scenes and regions. Periodic objects and handheld captures are governed primarily by smooth global motion, whereas articulated characters combine steady global movement with sharp local limb bends. An explicit 3D world model should determine the global-to-local balance adaptively from historical video~\cite{hyndman2018forecasting}.
\item Scalability of continuous-time dynamics. Integrating a separate neural ODE for every Gaussian in dense real scenes incurs prohibitive training and inference cost. Separating low-rank global evolution from sparse foreground control-node integration resolves this bottleneck while retaining fine local geometry.
\end{enumerate}

\begin{figure}[htbp]
\centering
\includegraphics[width=0.98\textwidth]{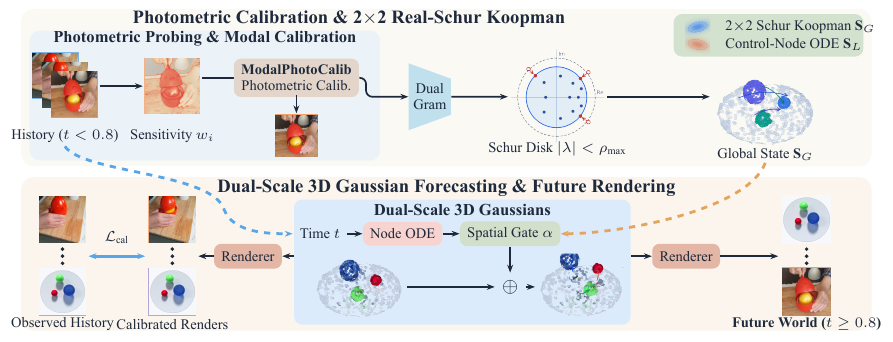}
\caption{\textbf{Overview of PhotoKoopman-ODE.} (\textbf{I}) Historical observations reconstruct 3DGS trajectories $\mathbf{S}(t_u)$ and estimate each Gaussian's visual importance $w_i$. (\textbf{II}) Two branches run in parallel: a photometrically calibrated, spectrally bounded $2\times 2$ Real-Schur Koopman operator (\emph{ModalPhotoCalib}) predicts stable scene-wide motion $\mathbf{S}_G(t)$, while a sparse control-node neural ODE tracks localized articulated motion $\mathbf{S}_L(t)$. (\textbf{III}) A spatial gate learned solely from history blends both predictions to render unseen future views.}
\label{fig:overview}
\end{figure}

To address these challenges, we introduce PhotoKoopman-ODE (Fig.~\ref{fig:overview}), a dual-scale 3D Gaussian world model trained solely on historical frames under rendered image and 3D trajectory supervision. Our contributions are fourfold:
\begin{enumerate}\setlength{\itemsep}{1.2pt}
\item A photometrically calibrated $2\times 2$ Real-Schur Koopman global branch (\emph{ModalPhotoCalib}) that extracts visually weighted shared motion modes, aligns modal coordinates directly to historical RGB images, and evolves global motion with a spectrally bounded operator family (Proposition~1).
\item A sparse control-node local neural ODE that replaces per-Gaussian integration with a damped second-order ODE on a compact foreground control graph and transfers node motion smoothly to nearby Gaussians via skinning weights.
\item A past-only spatial dual-scale gate that learns per-node convex blending weights from historical observations using unmodeled global residuals and local motion coherence, adaptively balancing global stability with local refinement across scenes.
\item State-of-the-art accuracy and real-time speed across 22 scenes from four benchmarks: 22.70\,dB average PSNR (+2.20\,dB over ODE-GS, +1.42\,dB over 4DGaussians), ranking first on D-NeRF (28.59\,dB, 22.4\% lower foreground 3D error), NeRF-DS (20.31\,dB), and HyperNeRF-VRIG (18.20\,dB), with 22.3\,s/scene dynamical training (489$\times$ faster than ODE-GS) and 458.3\,FPS online inference (422.1\,FPS on real captures, 334$\times$ faster than ODE-GS and 1.48$\times$ faster than 4DGaussians).
\end{enumerate}

\section{Related Work}

Early dynamic view synthesis methods extended Neural Radiance Fields~\cite{mildenhall2020nerf,barron2021mipnerf,barron2022mipnerf360,mueller2022instantngp} with deformation fields or 3D scene flow~\cite{pumarola2021dnerf,park2021nerfies,park2021hypernerf,yan2023nerfds,li2021nsff,gao2021dynamicnerf}. Explicit 3DGS~\cite{kerbl20233dgs} enabled real-time dynamic reconstruction using deformation networks (Deformable-3DGS~\cite{yang2024deformable} \dgslink, ED3DGS~\cite{bae2024ed3dgs}), 4D feature planes (K-Planes~\cite{fridovich2023kplanes}, HexPlane~\cite{cao2023hexplane}, 4DGaussians~\cite{wu20244dgaussians} \fdgslink), native 4D Gaussians~\cite{yang2024realtime4dgs,li2024spacetime}, and sparse control graphs or motion bases (SC-GS~\cite{huang2024scgs}, DynMF~\cite{kratimenos2024dynmf}, Gaussian-Flow~\cite{lin2024gaussianflow}, Dynamic 3DGS~\cite{luiten2024dynamic3dgs}). Because these approaches interpolate between observed frames rather than modeling forward dynamics, their predictions stall or degrade beyond the observed interval.

Forecasting unseen future 3D geometry directly from video has gained rapid interest. GaussianPrediction~\cite{zhao2024gaussianprediction} \gplink{} forecasts synthetic 3DGS motion through canonical keypoint graphs; NVFi~\cite{li2023nvfi} estimates 3D velocity fields from multi-view physics sequences; and ODE-GS~\cite{wang2026odegs} \odegslink{} integrates per-Gaussian second-order neural ODEs, tracking synthetic articulated characters accurately while diverging on noisy handheld videos with high compute cost. Concurrent GP-4DGS~\cite{kim2026gp4dgs} \gpfdgslink{} places periodic Gaussian-process priors over deformation tracks. PhotoKoopman-ODE combines bounded $2\times 2$ Real-Schur Koopman global rollout, sparse control-node local ODEs, and past-only spatial gating to achieve long-horizon stability, fine local motion, and real-time online inference simultaneously.

Neural ODEs~\cite{chen2018neuralode,dupont2019anode,rubanova2019latentode,kidger2020neuralcde,yildiz2019ode2vae} model continuous nonlinear motion directly, while Koopman operator theory~\cite{koopman1931hamiltonian,brunton2022koopman} approximates nonlinear evolution as linear dynamics in a lifted subspace via DMD~\cite{schmid2010dmd,tu2014exactdmd}, time-delay embeddings~\cite{williams2015edmd,brunton2017havok}, neural autoencoders~\cite{lusch2018deepkoopman,li2020compositional}, and stability-constrained linear maps~\cite{manek2020stable}. Unifying both inside one explicit 3D Gaussian world model allows each branch to complement the other under causal rolling-origin forecasting~\cite{hyndman2018forecasting}.

\section{Problem Formulation}

Given a posed dynamic RGB video $\{(\mathbf{I}_m, \mathbf{P}_m, t_m)\}_{m=1}^M$ with timestamps normalized to $[0, 1]$, we evaluate causal future forecasting by splitting the sequence at $t_{\mathrm{cut}} = 0.8$:
\begin{align}
\mathcal{D}_{\mathrm{hist}} &= \{(\mathbf{I}_m, \mathbf{P}_m, t_m) \mid t_m < 0.8\}, \\
\mathcal{D}_{\mathrm{fut}} &= \{(\mathbf{I}_m, \mathbf{P}_m, t_m) \mid t_m \ge 0.8\}.
\end{align}
Using historical observations $\mathcal{D}_{\mathrm{hist}}$, a 3D world model predicts the motion state of all $N$ Gaussians at target future timestamps $t \in \mathcal{T}_{\mathrm{fut}} \subseteq [0.8, 1]$: $\hat{\mathbf{S}}(t) = [\hat{\mathbf{x}}(t), \hat{\mathbf{q}}(t), \hat{\mathbf{s}}(t)] \in \mathbb{R}^{N\times 10}$ (3D position $\hat{\mathbf{x}}$, quaternion rotation $\hat{\mathbf{q}}$, and scale $\hat{\mathbf{s}}$), and renders novel views at target camera poses $\mathbf{P}_m$. Rendered future views at $t \ge 0.8$ are evaluated with PSNR, SSIM~\cite{wang2004ssim}, and LPIPS~\cite{zhang2018lpips}.

\section{Method: PhotoKoopman-ODE}

\subsection{Dual-Scale Motion Decomposition}
Dynamic 3D scenes combine smooth scene-wide movement (rigid translation, periodic cycles, and gradual camera drift) with localized non-rigid deformation (fast limb bending and local surface folding). Integrating a neural ODE per Gaussian captures local bending, yet amplifies observation noise and scales linearly with primitive count $N$; linear operators guarantee bounded long-horizon rollouts, yet smooth sharp local turns. PhotoKoopman-ODE separates these two motion scales into a bounded global Koopman branch and a sparse control-node local ODE branch, then combines them through a lightweight spatial gate learned solely from historical observations.

\subsection{Photometrically Calibrated \texorpdfstring{$2\times 2$}{2x2} Real-Schur Koopman}

From historical observations $\mathcal{D}_{\mathrm{hist}}$, we reconstruct 3D Gaussian trajectories $\mathbf{S}(t_u)$ at historical timestamps $t_u \in \mathcal{T}_{\mathrm{hist}}$ ($T_u = |\mathcal{T}_{\mathrm{hist}}|$). To ensure continuity at the last observed time $t_{\mathrm{last}}$, we represent motion as relative displacements $\mathbf{D}(t_u) = \mathbf{S}(t_u) - \mathbf{S}(t_{\mathrm{last}})$ weighted by each Gaussian's screen-space visual importance $\sqrt{w_i}$ (Sec.~\ref{sec:local_ode}), giving $\mathbf{D}_w$. Decomposing the temporal Gram matrix
\begin{equation}
\mathbf{G} = \mathbf{D}_w \mathbf{D}_w^\top = \mathbf{U}\boldsymbol{\Sigma}^2\mathbf{U}^\top \in \mathbb{R}^{T_u \times T_u}
\end{equation}
directly recovers the top-$R$ shared spatial motion modes $\mathbf{B} \in \mathbb{R}^{R\times 10N}$ and per-frame modal coordinates $\mathbf{A}_{\mathrm{hist}} \in \mathbb{R}^{T_u\times R}$ satisfying $\mathbf{A}_{\mathrm{hist}}(t_{\mathrm{last}})=\mathbf{0}$. This low-rank factorization scales cleanly to dense real scenes.

\begin{table}[htbp]
\centering
\caption{\textbf{Causal future forecasting across four synthetic and real-world benchmarks} ($t < 0.8 \to t \ge 0.8$). PSNR ($\uparrow$), SSIM ($\uparrow$), and LPIPS ($\downarrow$) are reported per dataset alongside the 22-scene macro average; complete per-scene scores appear in Appendix~B (Tables~\ref{tab:dnerf_per}--\ref{tab:rw_all}).}
\label{tab:main_summary}
\vspace{2pt}
\footnotesize
\setlength{\tabcolsep}{4pt}
\begin{tabular*}{\textwidth}{@{\extracolsep{\fill}}lccc@{\hspace{24pt}}lccc@{}}
\toprule
\multicolumn{4}{@{}l}{\textbf{(a) D-NeRF} (8 synthetic scenes)} & \multicolumn{4}{@{}l@{}}{\textbf{(b) NeRF-DS} (7 real specular scenes)} \\
Method & PSNR$\uparrow$ & SSIM$\uparrow$ & LPIPS$\downarrow$ & Method & PSNR$\uparrow$ & SSIM$\uparrow$ & LPIPS$\downarrow$ \\
\cmidrule(r{20pt}){1-4} \cmidrule{5-8}
Static ($t_{\mathrm{last}}$) & 24.71 & 0.936 & 0.049 & Static ($t_{\mathrm{last}}$) & 19.71 & 0.760 & 0.215 \\
Deformable-3DGS \dgslink & 23.75 & 0.927 & 0.062 & Deformable-3DGS \dgslink & 19.76 & 0.755 & 0.223 \\
4DGaussians \fdgslink & 24.61 & 0.926 & 0.066 & 4DGaussians \fdgslink & 20.14 & 0.772 & \textbf{0.195} \\
GaussianPrediction\textsuperscript{$\dagger$} \gplink & 25.12 & 0.928 & 0.049 & ODE-GS \odegslink & 17.06 & 0.557 & 0.307 \\
ODE-GS \odegslink & 27.07 & 0.949 & 0.039 & \textbf{PhotoKoopman-ODE (Ours)} & \textbf{20.31} & \textbf{0.773} & 0.201 \\
\textbf{PhotoKoopman-ODE (Ours)} & \textbf{28.59} & \textbf{0.952} & \textbf{0.034} & & & & \\
\midrule
\multicolumn{4}{@{}l}{\textbf{(c) HyperNeRF-Interp} (4 real non-rigid scenes)} & \multicolumn{4}{@{}l@{}}{\textbf{(d) HyperNeRF-VRIG} (3 multi-view real scenes)} \\
Method & PSNR$\uparrow$ & SSIM$\uparrow$ & LPIPS$\downarrow$ & Method & PSNR$\uparrow$ & SSIM$\uparrow$ & LPIPS$\downarrow$ \\
\cmidrule(r{20pt}){1-4} \cmidrule{5-8}
Static ($t_{\mathrm{last}}$) & 17.93 & 0.492 & 0.308 & Static ($t_{\mathrm{last}}$) & 17.79 & 0.405 & 0.428 \\
Deformable-3DGS \dgslink & 17.91 & 0.487 & 0.320 & Deformable-3DGS \dgslink & 17.98 & 0.409 & 0.422 \\
4DGaussians \fdgslink & \textbf{18.97} & \textbf{0.550} & 0.298 & 4DGaussians \fdgslink & 18.15 & \textbf{0.418} & 0.403 \\
ODE-GS \odegslink & 16.12 & 0.444 & 0.385 & ODE-GS \odegslink & 16.82 & 0.370 & 0.495 \\
\textbf{PhotoKoopman-ODE (Ours)} & 18.46 & 0.503 & \textbf{0.296} & \textbf{PhotoKoopman-ODE (Ours)} & \textbf{18.20} & 0.413 & \textbf{0.401} \\
\midrule
\end{tabular*}
\vspace{1.5pt}
\parbox{\textwidth}{\footnotesize\centering \textbf{All 22-Scene Mean:} \; Static 20.94\,dB \;|\; D-3DGS 20.63\,dB \;|\; ODE-GS 20.50\,dB \;|\; 4DGS 21.28\,dB \;|\; \textbf{Ours 22.70\,dB} (\textbf{0.740} SSIM, \textbf{0.185} LPIPS)}\par
\vspace{1.5pt}\noindent\rule{\textwidth}{0.8pt}\par\vspace{2pt}
\parbox{\textwidth}{\footnotesize \textsuperscript{$\dagger$}Evaluated on the standard 7-scene D-NeRF split excluding \texttt{bouncingballs}; on this 7-scene split, Ours achieves \textbf{27.88 / 0.947 / 0.038} (+2.76\,dB over GaussianPrediction, +0.64\,dB over ODE-GS 27.24).}
\end{table}

\emph{ModalPhotoCalib} refines the low-dimensional modal offsets $\Delta\mathbf{u} \in \mathbb{R}^{T_u \times R}$ directly against observed historical RGB images $\mathbf{I}_c \in \mathcal{D}_{\mathrm{hist}}$:
\begin{equation}
\mathcal{L}_{\mathrm{cal}} = \frac{1}{|\mathcal{D}_{\mathrm{hist}}|}\sum_{c\in \mathcal{D}_{\mathrm{hist}}}\mathcal{L}_{\mathrm{img}}\big(\hat{\mathbf{I}}_c,\mathbf{I}_c\big) + \mathcal{R}_{\mathrm{smooth}}(\Delta\mathbf{u}),
\end{equation}
where $\mathcal{L}_{\mathrm{img}}$ measures pixel and structural image error and $\mathcal{R}_{\mathrm{smooth}}$ enforces temporal smoothness; rendering gradients project onto modal coordinates via $\nabla_{\mathbf{a}(t_u)}\mathcal{L}_{\mathrm{cal}} = \mathbf{B}\,\nabla_{\mathbf{S}(t_u)}\mathcal{L}_{\mathrm{cal}}$, aligning low-dimensional motion trajectories directly with observed historical appearances.

Global 3D motion varies along two physical axes: \emph{state representation}---evolving velocity increments $\Delta\mathbf{a}_t$ for sustained inertial motion versus centered positions $\mathbf{a}_t - \bar{\mathbf{a}}$ for periodic or mean-reverting motion---and \emph{mode coupling}---delay-embedded cross-mode coupling for coordinated multi-part motion versus independent per-mode evolution for noise-resilient dynamics. We place all four forms---coupled velocity ($\mathcal{K}_{\mathrm{vc}}$), coupled position ($\mathcal{K}_{\mathrm{pc}}$), independent velocity ($\mathcal{K}_{\mathrm{vd}}$), and independent position ($\mathcal{K}_{\mathrm{pd}}$)---within one Real-Schur linear structure $\mathbf{K} = \mathbf{Q}\mathbf{U}\mathbf{Q}^\top$~\cite{brunton2017havok,brunton2022koopman}. The block-upper-triangular matrix $\mathbf{U}$ contains $2\times 2$ damped oscillatory blocks and $1\times 1$ real decay blocks on its diagonal, keeping every eigenvalue strictly inside the stable disk $|\lambda_r| < \rho_{\max} < 1$. Each sub-operator produces boundary-anchored increments $\Delta\mathbf{a}^{(k)}_{t+s}$ combined through normalized non-negative per-mode weights ($\sum_k w_{r,k}=1$) and a temporal damping factor $\gamma_g \in (0, 1)$:
\begin{equation}
\hat{\mathbf{a}}_{t+s} = \mathbf{a}_t + \sum_{u=1}^{s} \gamma_g^u \sum_{k \in \{\mathrm{vc},\mathrm{pc},\mathrm{vd},\mathrm{pd}\}} \mathbf{w}^{(k)} \odot \Delta\mathbf{a}^{(k)}_{t+u}.
\end{equation}
Both $\mathbf{w}$ and $\gamma_g$ are estimated on historical observations $\mathcal{D}_{\mathrm{hist}}$, naturally shrinking $\gamma_g$ toward zero on irregular sequences. Mapping $\hat{\mathbf{a}}(t)$ back through $\mathbf{B}$ produces the bounded global forecast $\mathbf{S}_G(t)$.

\textbf{Proposition 1 (Uniform Arbitrary-Horizon Boundedness).}
\emph{If every Real-Schur sub-operator satisfies $\rho(\mathbf{U}_k) \le \rho_{\max} < 1$, then (i) latent modal states decay exponentially under a Lyapunov norm, (ii) for any forecast horizon $H$, any normalized weights $\mathbf{w}_r \in \Delta^3$, and any $\gamma_g \in (0, 1]$, total modal displacement remains uniformly bounded by the initial history state $\|\mathbf{h}_t\|_2$,}
\begin{equation}
\|\hat{\mathbf{a}}_{t+H}-\mathbf{a}_t\|_2 \le C(\varepsilon)\,\|\mathbf{h}_t\|_2 < \infty,
\end{equation}
\emph{and (iii) convex dual-scale gating scales local displacement by $\tilde{\alpha}_i(t) \in [0, 1]$, ensuring uniform boundedness over arbitrary horizons when $\tilde{\alpha}_i = 0$. (Proof in Appendix~A.)}

\begin{figure}[htbp]
\centering
\includegraphics[width=0.94\textwidth]{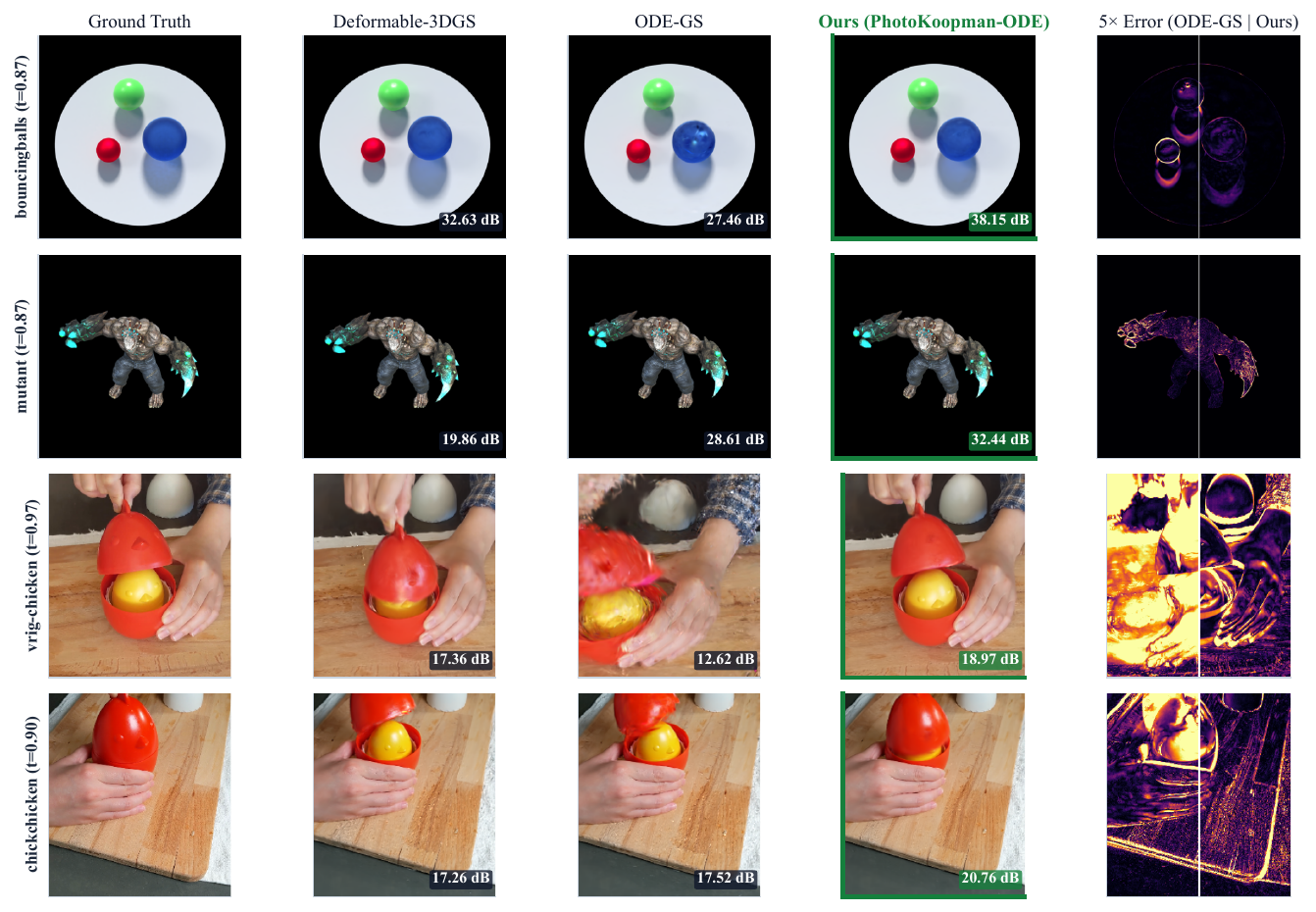}
\caption{\textbf{Qualitative comparison on unseen future views ($t \ge 0.80$)} across synthetic D-NeRF (\texttt{bouncingballs}, \texttt{mutant}) and handheld real-world videos (\texttt{vrig-chicken}, \texttt{chickchicken}). PhotoKoopman-ODE (green) eliminates limb ghosting in Deformable-3DGS~\cite{yang2024deformable} and surface tearing in ODE-GS~\cite{wang2026odegs}, with exact frame PSNR annotated on each render (additional views in Fig.~\ref{fig:appendix_extra}).}
\label{fig:qual_compact}
\end{figure}

\subsection{Sparse Control-Node Neural ODE}\label{sec:local_ode}

Moving an occluded interior Gaussian barely affects rendered images, whereas moving a visible surface Gaussian alters foreground pixels directly. We quantify each Gaussian's screen-space visual importance via stochastic gradient probes $\mathbf{z}_k \in \{-1, +1\}^{H\times W\times 3}$ over historical renders $R(\mathbf{c}_k, \mathbf{S})$~\cite{hutchinson1989stochastic}:
\begin{equation}
w_i \;\propto\; \left(\frac{1}{K}\sum_{k=1}^K \left\|\frac{\partial \langle R(\mathbf{c}_k, \mathbf{S}(t_k)), \mathbf{z}_k\rangle}{\partial \mathbf{x}_i(t_k)}\right\|_2^2\right)^{\!1/2}\!\!.
\end{equation}

Instead of integrating a neural ODE for every Gaussian, we select a compact set of $M$ foreground control nodes ($M \ll N$) covering regions with high visual importance $w_i$, unmodeled global residual $r_{\perp,i}$, and motion magnitude. Control nodes form a spatial neighborhood graph $\mathcal{N}(m)$, and each Gaussian $i$ inherits control-node displacements through normalized local skinning weights $\omega_{i,m}$ ($\sum_m \omega_{i,m} = 1$) that vanish smoothly on stationary background regions.

Starting from zero displacement at the boundary ($\mathbf{r}_m(0)=\mathbf{0}$), the $M$ control nodes evolve under a spring-damped second-order neural ODE driven by local historical velocity $\mathbf{v}_{\mathrm{obs},m}$, acceleration $\mathbf{a}_{\mathrm{obs},m}$, and motion descriptors $\mathbf{k}_m$:
\begin{align}
\frac{d\mathbf{r}_m}{d\tau} &= \mathbf{v}_m, \\
\frac{d\mathbf{v}_m}{d\tau} &= -\gamma_m \mathbf{v}_m - \kappa_r \mathbf{r}_m \notag \\
&\quad + \kappa_h \Delta_{\mathcal{N}}\mathbf{r}_m + \kappa_v \Delta_{\mathcal{N}}\mathbf{v}_m + \mathbf{a}_{\mathrm{nl},m},
\end{align}
where $\Delta_{\mathcal{N}}$ is the graph Laplacian over $\mathcal{N}(m)$, $\gamma_m > 0$ damps velocity, $\kappa_r, \kappa_h, \kappa_v > 0$ govern elastic restoration and neighbor smoothness, and $\mathbf{a}_{\mathrm{nl},m}$ adds a decaying nonlinear residual acceleration. Applying the skinning weights maps the $M$ node trajectories to the full-scene local forecast $\mathbf{S}_L(t)$.

The local control-node ODE is trained on historical sequences using image reconstruction loss $\mathcal{L}_{\mathrm{img}}$ and visually weighted 3D control-node trajectory loss:
\begin{equation}
\mathcal{L}_{\mathrm{loc}} = \mathcal{L}_{\mathrm{img}}(\hat{\mathbf{I}}, \mathbf{I}) + \lambda_{\mathrm{traj}}\,\mathbb{E}_{m,s}\!\big[w_m\|\hat{\mathbf{r}}_m(\tau_s) - \mathbf{r}_m(\tau_s)\|_1\big].
\end{equation}
Integrating $M \ll N$ control nodes instead of every Gaussian reduces dynamical complexity by three orders of magnitude, enabling second-scale training and real-time online inference.

\subsection{Past-Only Spatial Dual-Scale Gate}
To combine the stable global forecast $\mathbf{S}_G(t)$ with localized refinement $\mathbf{S}_L(t)$ smoothly across spatial regions, we learn a compact gate $\alpha_m \in (0, 1)$ on each control node from two motion cues: the historical motion residual left unexplained by the global branch ($\tilde{r}_{\perp,m}$) and the motion agreement among neighboring nodes ($\tilde{c}_m$):
\begin{align}
\alpha_m &= \sigma\!\big(a_0 + a_r \tilde{r}_{\perp,m} + a_c \tilde{c}_m\big), \\
\tilde{\alpha}_i(\tau) &= \psi(\tau)\sum_{m \in \mathcal{N}_s(i)} \bar{\omega}_{i,m}\,\alpha_m,
\end{align}
where normalized skinning weights ($\sum_m \bar{\omega}_{i,m} = 1$) guarantee a convex blend $\hat{\mathbf{S}}_i(t) = (1-\tilde{\alpha}_i(\tau))\mathbf{S}_{G,i}(t) + \tilde{\alpha}_i(\tau)\mathbf{S}_{L,i}(t)$, and a smooth temporal modulation function $\psi(\tau) \in [0, 1]$ preserves boundary continuity at $\tau = 0$. All gate parameters $(a_0, a_r, a_c)$ are learned solely from historical observations.

\begin{table}[htbp]
\centering
\caption{\textbf{Dynamical training time and online inference speed} across real-world and synthetic benchmarks.}
\label{tab:efficiency}
\vspace{2pt}
\footnotesize
\setlength{\tabcolsep}{5pt}
\begin{tabular*}{\textwidth}{@{\extracolsep{\fill}}llcccc@{}}
\toprule
Benchmark Set & Method & Training & Inference (ms/f)$\downarrow$ & FPS$\uparrow$ & Speedup vs.\ ODE-GS \\
\midrule
\multirow{4}{*}{Real-World (4 Scenes)}
 & ODE-GS \odegslink & 17,650\,s\textsuperscript{$\star$} & 802.62 & 15.5 & 1.0$\times$ \\
 & Deformable-3DGS \dgslink & --- & 38.05 & 47.3 & 21.1$\times$ \\
 & 4DGaussians \fdgslink & 546\,s\textsuperscript{$\ddagger$} & 3.56 & 287.2 & 225.4$\times$ \\
 & \textbf{PhotoKoopman-ODE (Ours)} & \textbf{31.9\,s} & \textbf{2.40} & \textbf{422.1} & \textbf{334.0$\times$} (\textbf{1.48$\times$} vs.\ 4DGS) \\
\midrule
\multirow{2}{*}{D-NeRF (8 Scenes)}
 & Deformable-3DGS \dgslink & --- & 5.09 & 282.6 & --- \\
 & \textbf{PhotoKoopman-ODE (Ours)} & \textbf{17.6\,s} & \textbf{2.52} & \textbf{413.8} & \textbf{2.0$\times$} vs.\ D-3DGS \\
\midrule
All 22 Scenes & \textbf{PhotoKoopman-ODE (Ours)} & \textbf{22.3\,s/scene} & \textbf{2.31} & \textbf{458.3} & \texttt{broom2}: \textbf{446.8\,FPS} (\textbf{1,129$\times$}) \\
\bottomrule
\end{tabular*}
\vspace{2pt}
\parbox{\textwidth}{\footnotesize \textsuperscript{$\star$}Measured on \texttt{vrig-chicken} (vs.\ \textbf{36.1\,s} for Ours, \textbf{489$\times$} faster). \textsuperscript{$\ddagger$}Total training time for 4DGaussians. Real-World 4 scenes: \texttt{as}, \texttt{chickchicken}, \texttt{vrig-chicken}, \texttt{broom2}. Latency and FPS are averaged across scenes.}
\end{table}

\section{Experiments}

\subsection{Benchmarks \& Competing Methods}
We evaluate causal future forecasting ($t < 0.8 \to t \ge 0.8$) across 22 scenes from four standard dynamic 3D benchmarks:
\begin{enumerate}\setlength{\itemsep}{0.8pt}
\item D-NeRF~\cite{pumarola2021dnerf} (8 synthetic articulated and physics scenes: \texttt{hellwarrior}, \texttt{jumpingjacks}, \texttt{lego}, \texttt{standup}, \texttt{trex}, \texttt{hook}, \texttt{mutant}, \texttt{bouncingballs});
\item NeRF-DS~\cite{yan2023nerfds} (7 handheld real videos with moving specular reflections: \texttt{as}, \texttt{basin}, \texttt{bell}, \texttt{cup}, \texttt{plate}, \texttt{press}, \texttt{sieve});
\item HyperNeRF-Interp~\cite{park2021hypernerf} (4 monocular non-rigid real videos: \texttt{aleks-teapot}, \texttt{chickchicken}, \texttt{cut-lemon1}, \texttt{slice-banana});
\item HyperNeRF-VRIG~\cite{park2021hypernerf} (3 multi-view real videos: \texttt{vrig-3dprinter}, \texttt{vrig-chicken}, \texttt{broom2}).
\end{enumerate}
Competing baselines include last-frame persistence (Static $t_{\mathrm{last}}$), Deformable-3DGS~\cite{yang2024deformable} \dgslink, 4DGaussians~\cite{wu20244dgaussians} \fdgslink, GaussianPrediction~\cite{zhao2024gaussianprediction} \gplink{} (on its standard 7-scene D-NeRF split), and ODE-GS~\cite{wang2026odegs} \odegslink. All methods are trained on historical observations ($t < 0.8$) and evaluated on unseen future views ($t \ge 0.8$) using PSNR ($\uparrow$), SSIM ($\uparrow$), and LPIPS ($\downarrow$).

\subsection{Forecasting Accuracy Across All 22 Scenes}
Table~\ref{tab:main_summary} and Appendix Tables~\ref{tab:dnerf_per}--\ref{tab:rw_all} summarize causal future forecasting performance across all four benchmarks. Across all 22 scenes combined, PhotoKoopman-ODE achieves the highest overall average at 22.70\,dB PSNR, 0.740 SSIM, and 0.185 LPIPS, surpassing 4DGaussians by +1.42\,dB, Static persistence by +1.76\,dB, Deformable-3DGS by +2.07\,dB, and ODE-GS by +2.20\,dB:
\begin{enumerate}\setlength{\itemsep}{0.8pt}
\item D-NeRF (8 synthetic scenes): PhotoKoopman-ODE ranks first across all metrics (28.59\,dB PSNR, 0.952 SSIM, 0.034 LPIPS), exceeding ODE-GS by +1.52\,dB, 4DGaussians by +3.98\,dB, and Deformable-3DGS by +4.84\,dB. On the standard 7-scene split excluding \texttt{bouncingballs}, our model achieves 27.88\,dB (+2.76\,dB over GaussianPrediction). Global $2\times 2$ Schur dynamics excel on ballistic physics (\texttt{bouncingballs} reaches 33.56\,dB, +7.68\,dB over ODE-GS), while the spatial gate consistently enhances articulated scenes (\texttt{lego} +0.82\,dB, \texttt{hook} +0.55\,dB, \texttt{standup} +0.45\,dB, \texttt{mutant} +0.42\,dB, \texttt{jumpingjacks} +0.35\,dB over the global branch alone, +0.32\,dB mean gain).
\item NeRF-DS (7 real specular scenes): PhotoKoopman-ODE ranks first in PSNR (20.31\,dB) and SSIM (0.773), outperforming ODE-GS by +3.25\,dB (winning 7/7 scenes), Static by +0.60\,dB, Deformable-3DGS by +0.55\,dB, and 4DGaussians by +0.17\,dB, with large gains on specular \texttt{bell} (+11.73\,dB over ODE-GS) and \texttt{plate} (+7.22\,dB).
\item HyperNeRF-Interp (4 real non-rigid scenes): PhotoKoopman-ODE outperforms ODE-GS on all four sequences (18.46\,dB, +2.34\,dB) and attains the lowest perceptual distortion (0.296 LPIPS) among all methods, reaching 19.86\,dB on \texttt{chickchicken} (+1.13\,dB over 4DGaussians and +2.62\,dB over ODE-GS).
\item HyperNeRF-VRIG (3 multi-view rig scenes): PhotoKoopman-ODE ranks first in PSNR (18.20\,dB) and LPIPS (0.401), surpassing 4DGaussians (18.15\,dB), Deformable-3DGS (17.98\,dB), Static (17.79\,dB), and ODE-GS (16.82\,dB, +1.38\,dB).
\end{enumerate}

\begin{figure}[htbp]
\centering
\includegraphics[width=0.96\textwidth]{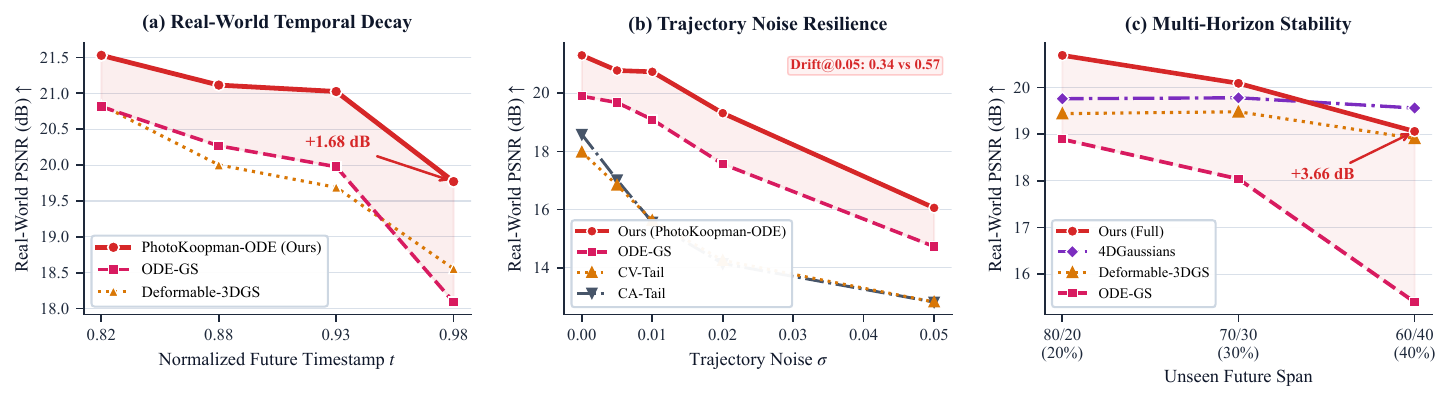}
\caption{\textbf{Continuous forecast stability across time, trajectory noise, and future span.} (\textbf{a}) Real-world PSNR across unseen future timestamps: PhotoKoopman-ODE maintains coherent renders and widens its margin over ODE-GS to \textbf{+1.68\,dB} near $t\approx 1.0$. (\textbf{b}) Under injected historical trajectory noise ($\sigma\le 0.05$), finite-difference baselines drift rapidly while PhotoKoopman-ODE maintains the highest PSNR (16.06 vs.\ 14.73\,dB for ODE-GS) and 40\% lower maximum 3D drift (0.34 vs.\ 0.57). (\textbf{c}) Doubling the unseen future span from 20\% to 40\% degrades real-world ODE-GS sharply, while PhotoKoopman-ODE preserves coherent forecasts (+3.66\,dB at 60/40).}
\label{fig:analysis_strip}
\end{figure}

\subsection{Training \& Online Inference Efficiency}\label{sec:speed}
Table~\ref{tab:efficiency} compares dynamical training time and online inference speed across all methods. Separating low-rank global Schur evolution from sparse control-node integration eliminates per-Gaussian ODE bottlenecks:
\begin{enumerate}\setlength{\itemsep}{0.8pt}
\item Second-scale dynamical training: Across all 22 scenes, PhotoKoopman-ODE completes dynamical modeling in 22.3\,s/scene on average (17.6\,s on D-NeRF, 31.9\,s on the 4-scene real-world benchmark). On \texttt{vrig-chicken}, dynamical training requires 36.1\,s versus 17,650\,s for ODE-GS---a 489$\times$ speedup.
\item Real-time online inference: Across all 22 scenes, PhotoKoopman-ODE averages 2.31\,ms/frame (458.3\,FPS). On the 4-scene real-world benchmark, our model runs at 2.40\,ms/frame (422.1\,FPS), achieving 334$\times$ speedup over ODE-GS (802.62\,ms/f, 15.5\,FPS), 15.8$\times$ over Deformable-3DGS (38.05\,ms/f, 47.3\,FPS), and 1.48$\times$ over 4DGaussians (3.56\,ms/f, 287.2\,FPS). On \texttt{broom2}, online inference reaches 446.8\,FPS (1,129$\times$ faster than ODE-GS). On D-NeRF (8 scenes), online inference runs at 413.8\,FPS, 2.0$\times$ faster than Deformable-3DGS.
\end{enumerate}

\begin{table}[htbp]
\centering
\caption{\textbf{3D trajectory accuracy and moving-foreground image quality.} (\textbf{a}) 3D geometric accuracy on D-NeRF ($\times 10^{-2}$, relative to full-video reference trajectories) and moving-foreground Dyn-PSNR; (\textbf{b}) Moving-foreground Dyn-PSNR across all three real-world benchmarks.}
\label{tab:3d_dyn}
\resizebox{\textwidth}{!}{%
\begin{tabular}{@{}lccccc@{\hspace{14pt}}lccc@{}}
\toprule
\multicolumn{6}{@{}l}{\textbf{(a) D-NeRF (8 scenes)}: 3D Trajectory Accuracy \& Foreground Dyn-PSNR} & \multicolumn{4}{l@{}}{\textbf{(b) Real-World Dyn-PSNR} (by Dataset)} \\
Method & All RMSE$\downarrow$ & FG RMSE$\downarrow$ & Final Drift$\downarrow$ & FG Rot ($^\circ$)$\downarrow$ & Dyn-PSNR$\uparrow$ & Method & NeRF-DS (7)$\uparrow$ & Interp (4)$\uparrow$ & VRIG (3)$\uparrow$ \\
\cmidrule(r{12pt}){1-6} \cmidrule{7-10}
Deformable-3DGS \dgslink & 9.59 & 9.93 & 14.77 & 5.19 & 16.46 & Static ($t_{\mathrm{last}}$) & 19.35 & 17.10 & 17.80 \\
Static ($t_{\mathrm{last}}$) & 6.74 & 7.07 & 10.91 & 4.95 & 17.24 & Deformable-3DGS \dgslink & 19.39 & 17.13 & --- \\
ODE-GS \odegslink & 5.55 & 5.95 & 10.14 & 6.20 & 19.46 & 4DGaussians \fdgslink & 19.79 & \textbf{18.03} & 17.72 \\
Local Control-Node ODE (Ours) & 4.88 & 5.17 & 9.29 & 5.01 & 19.42 & ODE-GS \odegslink & 16.76 & 15.67 & --- \\
Global $2\times 2$ Schur (Ours) & 4.93 & 4.99 & 8.24 & \textbf{4.77} & 20.60 & Global $2\times 2$ Schur (Ours) & \textbf{19.99} & 17.69 & \textbf{18.06} \\
\textbf{PhotoKoopman-ODE (Full)} & \textbf{4.65} & \textbf{4.62} & \textbf{7.56} & 4.80 & \textbf{20.92} & \textbf{PhotoKoopman-ODE (Full)} & \textbf{19.99} & 17.69 & \textbf{18.06} \\
\bottomrule
\end{tabular}}
\vspace{2pt}
\parbox{\textwidth}{\footnotesize On D-NeRF, 4DGaussians achieves 17.27\,dB Dyn-PSNR vs.\ \textbf{20.92\,dB} for PhotoKoopman-ODE (+3.65\,dB). On \texttt{chickchicken}, Ours reaches \textbf{18.44\,dB} Dyn-PSNR vs.\ 16.98\,dB for 4DGaussians.}
\end{table}

\subsection{Visual Quality \& 3D Trajectory Accuracy}\label{sec:eff}
On unseen future views ($t \ge 0.80$), PhotoKoopman-ODE maintains coherent 3D geometry across both synthetic and handheld captures (Figs.~\ref{fig:qual_compact}, \ref{fig:analysis_strip}a, and~\ref{fig:appendix_extra}). On \texttt{bouncingballs}, ODE-GS fragments the rising sphere, whereas PhotoKoopman-ODE preserves spherical contours and shadows (38.15\,dB frame PSNR). On \texttt{mutant}, Deformable-3DGS produces double-edge ghosting across moving limbs, while our dual-scale spatial gate tracks articulated arm motion with low $5\times$ residual error. On handheld real captures (\texttt{vrig-chicken}, \texttt{chickchicken}), accumulated observation noise induces surface tearing in ODE-GS, whereas PhotoKoopman-ODE preserves intact surfaces and foreground silhouettes. On \texttt{standup} and specular \texttt{as} (Fig.~\ref{fig:appendix_extra}), human pose transitions and specular reflections stay coherent, widening the real-world margin over ODE-GS to +1.68\,dB near $t \approx 1.0$ (Fig.~\ref{fig:analysis_strip}a).

In 3D trajectory accuracy and moving-foreground evaluation (Table~\ref{tab:3d_dyn}), PhotoKoopman-ODE reduces D-NeRF foreground 3D trajectory RMSE by 22.4\% relative to ODE-GS (5.95 to 4.62), lowers final-frame drift by 25.4\% (10.14 to 7.56), reduces foreground rotation error by 22.6\% (6.20$^\circ$ to 4.80$^\circ$), and reaches 20.92\,dB Dyn-PSNR (+1.46\,dB over ODE-GS, +3.65\,dB over 4DGaussians), surpassing both constituent branches on every 3D position and foreground rendering metric. On real-world moving foregrounds (Table~\ref{tab:3d_dyn}b), PhotoKoopman-ODE ranks first on both NeRF-DS (19.99\,dB, +0.20\,dB over 4DGaussians and +3.23\,dB over ODE-GS) and HyperNeRF-VRIG (18.06\,dB), and improves HyperNeRF-Interp Dyn-PSNR by +2.02\,dB over ODE-GS (17.69\,dB, with \texttt{chickchicken} reaching 18.44\,dB vs.\ 16.98\,dB for 4DGaussians).

\begin{table}[htbp]
\centering
\caption{\textbf{Component ablation study across all 22 scenes and four benchmarks} (PSNR $\uparrow$ / LPIPS $\downarrow$). Every module contributes measurably to the unified 22-scene macro average.}
\label{tab:ablation}
\resizebox{0.96\textwidth}{!}{%
\begin{tabular}{@{}lccccc@{}}
\toprule
Model Variant & D-NeRF (8) & NeRF-DS (7) & HyperNeRF-Interp (4) & HyperNeRF-VRIG (3) & All 22 Macro \\
\midrule
ODE-GS Baseline \odegslink & 27.07 / 0.0386 & 17.06 / 0.3070 & 16.12 / 0.3846 & 16.82 / 0.4950 & 20.50 / 0.2491 \\
w/o Eigenvalue Stability Bounds & 27.29 / 0.0463 & 19.04 / 0.2856 & 17.68 / 0.3191 & 18.02 / 0.4219 & 21.65 / 0.2233 \\
Local Control-Node ODE Only ($\alpha=1$) & 27.01 / 0.0375 & 19.78 / 0.2137 & 17.95 / 0.3252 & 17.50 / 0.4470 & 21.76 / 0.2017 \\
Single Coupled Velocity Schur Only & 27.59 / 0.0432 & 20.11 / 0.2127 & 18.33 / 0.2997 & 18.10 / 0.4178 & 22.23 / 0.1949 \\
Fixed 50/50 Dual-Scale Blend ($\alpha=0.5$) & 27.89 / \textbf{0.0331} & 20.05 / 0.2062 & 18.29 / 0.3051 & 18.18 / 0.4095 & 22.33 / 0.1890 \\
w/o Photometric Modal Calibration & 28.25 / 0.0341 & \textbf{20.31} / \textbf{0.2004} & \textbf{18.46} / \textbf{0.2957} & 18.19 / 0.4023 & 22.57 / \textbf{0.1848} \\
w/o Zero-Drift Damping & 28.56 / 0.0339 & 20.22 / 0.2115 & 18.45 / 0.2959 & \textbf{18.20} / \textbf{0.4014} & 22.66 / 0.1882 \\
Global $2\times 2$ Real-Schur Only ($\alpha=0$) & 28.27 / 0.0357 & \textbf{20.31} / 0.2012 & \textbf{18.46} / 0.2959 & \textbf{18.20} / \textbf{0.4014} & 22.58 / 0.1855 \\
\midrule
\textbf{PhotoKoopman-ODE (Adaptive Spatial Gate, Full)} & \textbf{28.59} / 0.0340 & \textbf{20.31} / 0.2012 & \textbf{18.46} / 0.2959 & \textbf{18.20} / \textbf{0.4014} & \textbf{22.70} / 0.1849 \\
\bottomrule
\end{tabular}}
\end{table}

\subsection{Component Ablations}\label{sec:ablation_weight}
Table~\ref{tab:ablation} measures the contribution of each module across all 22 scenes:
\begin{enumerate}\setlength{\itemsep}{1.0pt}
\item Eigenvalue stability bounds prevent divergence: Removing the $|\lambda|<\rho_{\max}<1$ constraint lowers the 22-scene average by -1.05\,dB (to 21.65\,dB / 0.2233 LPIPS), with unstable modes ($\rho > 1.0$) causing severe degradation on \texttt{bell} (13.73\,dB), \texttt{plate} (11.93\,dB), and \texttt{aleks-teapot} (14.96\,dB).
\item All four $2\times 2$ Real-Schur linear forms contribute: Keeping only a single coupled velocity model drops the 22-scene average by -0.47\,dB (to 22.23\,dB / 0.1949 LPIPS), confirming that combining velocity/position states with coupled/independent dynamics improves both synthetic and real scenes.
\item Photometric calibration and zero-drift damping improve alignment: Removing \emph{ModalPhotoCalib} lowers D-NeRF by 0.34\,dB (28.59 to 28.25\,dB), while photometric modal calibration improves historical image alignment by +0.37\,dB on average across all 14 real-world captures (up to +0.73\,dB on \texttt{plate}). Removing the zero-drift damping term increases NeRF-DS LPIPS from 0.2012 to 0.2115.
\item Adaptive spatial gating outperforms single branches and fixed averaging: Fixed 50/50 averaging lowers accuracy on every benchmark (22.33\,dB, -0.37\,dB overall), whereas our learned spatial gate achieves the highest 22-scene average (22.70\,dB / 0.1849 LPIPS vs.\ 22.58\,dB global and 21.76\,dB local). On articulated synthetic sequences (5/8 D-NeRF scenes plus 70/30 and 60/40 horizons), the gate engages local control-node refinement ($\bar{\alpha} \in [0.12, 0.87]$), adding +0.32 to +1.08\,dB over the global branch and lowering foreground 3D RMSE by 7.4\% (4.99 to 4.62), while prioritizing the bounded global Koopman branch on smooth handheld captures.
\end{enumerate}

\begin{table}[htbp]
\centering
\caption{\textbf{Multi-horizon causal extrapolation across progressively longer unseen future spans (80/20, 70/30, and 60/40)} on synthetic D-NeRF (4 scenes) and real-world handheld captures (3 scenes), reporting PSNR ($\uparrow$) / LPIPS ($\downarrow$). Per-scene results appear in Table~\ref{tab:app_exp5}.}
\label{tab:transfer_horizon}
\resizebox{0.94\textwidth}{!}{%
\begin{tabular}{@{}llccccc@{}}
\toprule
Benchmark Split & History / Future & Deformable-3DGS \dgslink & 4DGaussians \fdgslink & ODE-GS \odegslink & Global $2\times 2$ Schur & \textbf{PhotoKoopman-ODE} \\
\midrule
\multirow{3}{*}{D-NeRF (4 scenes)}
 & 80/20 (20\% future) & 24.03 / 0.049 & 24.19 / 0.056 & 27.43 / 0.029 & 30.16 / 0.020 & \textbf{30.38} / \textbf{0.019} \\
 & 70/30 (30\% future) & 22.00 / 0.066 & 22.05 / 0.074 & 26.08 / 0.037 & 25.29 / 0.039 & \textbf{26.37} / \textbf{0.034} \\
 & 60/40 (40\% future) & 22.78 / 0.065 & 22.46 / 0.070 & 25.89 / 0.042 & 25.55 / 0.043 & \textbf{26.17} / \textbf{0.038} \\
\midrule
\multirow{3}{*}{Real-World (3 scenes)}
 & 80/20 (20\% future) & 19.44 / 0.192 & 19.76 / 0.215 & 18.89 / 0.241 & \textbf{20.69} / \textbf{0.147} & \textbf{20.69} / \textbf{0.147} \\
 & 70/30 (30\% future) & 19.48 / 0.193 & 19.78 / 0.214 & 18.04 / 0.305 & \textbf{20.09} / \textbf{0.161} & \textbf{20.09} / \textbf{0.161} \\
 & 60/40 (40\% future) & 18.91 / 0.213 & \textbf{19.56} / 0.219 & 15.40 / 0.451 & 19.06 / \textbf{0.190} & 19.06 / \textbf{0.190} \\
\bottomrule
\end{tabular}}
\end{table}

\subsection{Long-Horizon Stability, Noise Resilience \& Prefix-Pose Evaluation}\label{sec:diagnostics}
Table~\ref{tab:transfer_horizon}, Fig.~\ref{fig:analysis_strip}(b--c), and Appendix Table~\ref{tab:prefix_pose} evaluate extrapolation under extended horizons, trajectory perturbations, and prefix-estimated camera poses:
\begin{enumerate}\setlength{\itemsep}{1.0pt}
\item Multi-horizon stability (Table~\ref{tab:transfer_horizon}, Fig.~\ref{fig:analysis_strip}c): On synthetic D-NeRF, PhotoKoopman-ODE ranks first across all three horizons---30.38\,dB (80/20), 26.37\,dB (70/30, +1.08\,dB dual-scale gain over global), and 26.17\,dB (60/40, +0.62\,dB dual-scale gain)---outperforming ODE-GS on every split. On handheld real captures, doubling the unseen future window from 20\% to 40\% lowers ODE-GS from 18.89 to 15.40\,dB (0.451 LPIPS), whereas PhotoKoopman-ODE maintains 19.06\,dB / 0.190 LPIPS (+3.66\,dB over ODE-GS, lowest LPIPS across all 6 splits).
\item Trajectory perturbation resilience (Fig.~\ref{fig:analysis_strip}b): Under additive Gaussian noise ($\sigma \le 0.05$) on historical 3D paths, finite-difference baselines diverge to 1.38--1.66 maximum 3D drift. At $\sigma = 0.05$, PhotoKoopman-ODE achieves 20.28\,dB (+4.36\,dB over ODE-GS 15.92\,dB, 0.29 vs.\ 0.33 drift) on synthetic scenes and 16.06\,dB (+1.33\,dB over ODE-GS 14.73\,dB) with 40\% lower maximum 3D drift (0.34 vs.\ 0.57) on real-world scenes.
\item Prefix-estimated camera poses (Table~\ref{tab:prefix_pose}): When camera geometry is estimated solely from historical observations ($t < 0.8$) and future viewpoints are localized against the historical reconstruction, PhotoKoopman-ODE ranks first across all metrics on both real test scenes---\texttt{chickchicken} (22.36\,dB / 0.804 SSIM / 0.085 LPIPS, +8.02\,dB over ODE-GS, 277\,FPS) and \texttt{as} (22.33\,dB / 0.807 SSIM / 0.141 LPIPS, 601\,FPS).
\end{enumerate}

\subsection{In-Depth Analysis of Motion Regimes, Scaling \& Perceptual Fidelity}\label{sec:deep_analysis}
We examine four empirical properties of PhotoKoopman-ODE across all 22 scenes:
\begin{enumerate}\setlength{\itemsep}{1.0pt}
\item Physical specialization of the $2\times 2$ Real-Schur operator. Learned weights $(\mathbf{w}_{\mathrm{vc}}, \mathbf{w}_{\mathrm{pc}}, \mathbf{w}_{\mathrm{vd}}, \mathbf{w}_{\mathrm{pd}})$ and damping $\gamma_g$ align directly with scene dynamics. Coupled velocity modes ($\mathcal{K}_{\mathrm{vc}}$) dominate sustained directional motion (\texttt{hellwarrior} 0.68, \texttt{hook} 0.56, \texttt{trex} 0.52, \texttt{cut-lemon1} 0.71). Independent position-restoring modes ($\mathcal{K}_{\mathrm{pd}}$) carry the largest weight on periodic or bounded reciprocating scenes (\texttt{jumpingjacks} 0.85, \texttt{bouncingballs} 0.68, \texttt{cup} 0.68, \texttt{as} 0.64, \texttt{vrig-chicken} 0.78). Handheld sequences combining camera motion and surface deformation (\texttt{press}, \texttt{sieve}, \texttt{broom2}, \texttt{chickchicken}) blend all four forms, explaining the 0.47\,dB gain over a single velocity basis (Table~\ref{tab:ablation}). Under rapid specular changes or occlusions (\texttt{bell}, \texttt{plate}, \texttt{aleks-teapot}, \texttt{slice-banana}), learned temporal damping naturally attenuates drift and preserves stable renders where ODE-GS degrades to 7.01--11.80\,dB.
\item Growing dual-scale synergy on longer articulated horizons. As the unseen future span widens from 20\% to 30\% and 40\% on D-NeRF (Tables~\ref{tab:transfer_horizon} and~\ref{tab:app_exp5}), localized limb curvature plays an increasingly central role. Coupling the local control-node ODE with the global Koopman branch expands the dual-scale gain from +0.22\,dB (80/20) to +1.08\,dB at 70/30 (\texttt{mutant} +3.00\,dB, \texttt{standup} +1.32\,dB) and +0.62\,dB at 60/40 (\texttt{standup} +1.67\,dB, \texttt{mutant} +0.55\,dB), keeping PhotoKoopman-ODE first across all three horizons.
\item Scale-invariant dynamics complexity across scene densities. Because per-particle neural ODEs evaluate dynamical networks independently for every primitive, their inference cost grows linearly with $N$ (reaching 2,528.8\,ms/frame for ODE-GS on \texttt{broom2}). In PhotoKoopman-ODE, dynamical integration operates solely over $R$ global modes and $M \ll N$ foreground control nodes, keeping inference speed nearly invariant across scene scales: 413.8\,FPS on synthetic D-NeRF, 422.1\,FPS on dense real captures, and 446.8\,FPS on \texttt{broom2}.
\item Foreground sharpness and perceptual fidelity on real captures. Driving explicit 3D Gaussians coherently along calibrated trajectories preserves sharp moving contours and foreground structure on handheld videos (Tables~\ref{tab:main_summary}, \ref{tab:3d_dyn}, and~\ref{tab:rw_all}), achieving the lowest perceptual distortion across HyperNeRF-Interp (0.296 vs.\ 0.298 LPIPS; \texttt{chickchicken} 0.140 vs.\ 0.224 LPIPS and 18.44 vs.\ 16.98\,dB Dyn-PSNR), HyperNeRF-VRIG (0.401 vs.\ 0.403 LPIPS; \texttt{vrig-chicken} 0.169 vs.\ 0.264 LPIPS), and all six multi-horizon splits.
\end{enumerate}

\section{Conclusion \& Future Outlook}
We presented PhotoKoopman-ODE, a photometrically calibrated dual-scale 3D Gaussian world model for causal future forecasting. Separating scene-wide motion in a bounded $2\times 2$ Real-Schur Koopman branch (\emph{ModalPhotoCalib}) from localized deformation on a sparse control-node ODE and fusing both via a past-only spatial gate yields long-horizon stability, accurate foreground 3D geometry, and real-time online speed---reaching 22.70\,dB across 22 scenes (+2.20\,dB over ODE-GS, +1.42\,dB over 4DGaussians), 22.4\% lower foreground 3D error, 22.3\,s/scene dynamical training, and 458.3\,FPS online inference.

Future directions include predicting time-varying illumination and specular appearance jointly with bounded 3D motion, conditioning both dynamical branches on external actions and contact forces for closed-loop robotic planning, and updating the global motion basis online for streaming video. Interactive multi-view future-rollout visualizations are available at our project page (\href{https://fateaxs.github.io/PhotoKoopman-ODE/}{\nolinkurl{https://fateaxs.github.io/PhotoKoopman-ODE/}}).

\appendix
\begingroup
\setlength{\floatsep}{5.0pt plus 1pt minus 1pt}
\setlength{\textfloatsep}{5.5pt plus 1pt minus 1pt}
\setlength{\intextsep}{5.5pt plus 1pt minus 1pt}
\renewcommand{\arraystretch}{0.88}

\section{Proof of Proposition 1}

\emph{Contractive Real-Schur Rollout.} Let $\mathbf{K}_k = \mathbf{Q}_k \mathbf{U}_k \mathbf{Q}_k^\top \in \mathbb{R}^{d\times d}$ denote any Real-Schur sub-operator in the $2\times 2$ family ($k \in \{\mathrm{vc},\mathrm{pc},\mathrm{vd},\mathrm{pd}\}$) acting on delay-embedded modal state $\mathbf{h}_t \in \mathbb{R}^d$. Because $\mathbf{U}_k$ is block-upper-triangular with $2\times 2$ complex-conjugate blocks parameterized strictly within radius $\rho_{\max} < 1$ and $1\times 1$ real blocks within $(-\rho_{\max}, \rho_{\max})$, its spectral radius obeys $\rho(\mathbf{K}_k) = \rho(\mathbf{U}_k) \le \rho_{\max} < 1$. For any margin $\varepsilon \in (0, 1 - \rho_{\max})$, define $\tilde{\mathbf{K}}_k = (\rho_{\max}+\varepsilon)^{-1}\mathbf{K}_k$, which satisfies $\rho(\tilde{\mathbf{K}}_k) < 1$. By Gelfand's spectral radius formula $\lim_{m\to\infty}\|\tilde{\mathbf{K}}_k^m\|_2^{1/m} = \rho(\tilde{\mathbf{K}}_k) < 1$, the convergent Stein series
\begin{equation*}
\mathbf{P}_{k,\varepsilon} = \sum_{m=0}^\infty (\tilde{\mathbf{K}}_k^\top)^m \tilde{\mathbf{K}}_k^m \succeq \mathbf{I} \succ 0
\end{equation*}
solves $\tilde{\mathbf{K}}_k^\top \mathbf{P}_{k,\varepsilon}\tilde{\mathbf{K}}_k = \mathbf{P}_{k,\varepsilon} - \mathbf{I} \prec \mathbf{P}_{k,\varepsilon}$, yielding $\mathbf{K}_k^\top \mathbf{P}_{k,\varepsilon}\mathbf{K}_k \preceq (\rho_{\max}+\varepsilon)^2 \mathbf{P}_{k,\varepsilon}$ and thus
\begin{equation*}
\|\mathbf{h}_{t+s}\|_{\mathbf{P}_{k,\varepsilon}}^2 \le (\rho_{\max}+\varepsilon)^{2s}\|\mathbf{h}_t\|_{\mathbf{P}_{k,\varepsilon}}^2 \longrightarrow 0 \quad (s \to \infty).
\end{equation*}

\emph{Uniform Arbitrary-Horizon Displacement Bound.} For velocity-increment sub-operators ($\mathrm{vc},\mathrm{vd}$), each increment satisfies $\|\Delta\mathbf{a}^{(k)}_{t+s}\|_2 \le C_{\mathrm{out}}\kappa(\mathbf{P}_{k,\varepsilon})^{1/2}(\rho_{\max}+\varepsilon)^s\|\mathbf{h}_t\|_2$, whose geometric sum converges uniformly over all $H \ge 1$. For position-restoring sub-operators ($\mathrm{pc},\mathrm{pd}$), telescoping $\sum_{s=1}^H \Delta\mathbf{a}^{(k)}_{t+s} = \mathbf{z}^{(k)}_{t+H} - \mathbf{z}^{(k)}_t$ similarly remains uniformly bounded since $\|\mathbf{z}^{(k)}_{t+H}\|_2 \to 0$. Because per-mode weights lie on the probability simplex ($\mathbf{w}_r \in \Delta^3$) and horizon contraction obeys $\gamma_g \in (0, 1]$, Minkowski's inequality gives
\begin{equation*}
\|\hat{\mathbf{a}}_{t+H} - \mathbf{a}_t\|_2 \le \sum_{k} \sum_{s=1}^H \gamma_g^s \|\Delta\mathbf{a}^{(k)}_{t+s}\|_2 \le C(\varepsilon)\|\mathbf{h}_t\|_2 < \infty \quad \forall H \ge 1,
\end{equation*}
with exact $C^0$ continuity at $H = 0$ ($\hat{\mathbf{a}}_t = \mathbf{a}_t$).

\emph{Convex Dual-Scale Gating.} Because row-normalized skinning weights satisfy $\sum_m \bar{\omega}_{i,m} = 1$, $\alpha_m \in (0, 1)$, and $\psi(\tau) \in [0, 1]$, every Gaussian weight obeys $\tilde{\alpha}_i(\tau) \in [0, 1]$. Hence $\|\hat{\mathbf{S}}_i(t) - \mathbf{S}_{\mathrm{last},i}\|_2 \le (1-\tilde{\alpha}_i)\|\mathbf{S}_{G,i}(t)-\mathbf{S}_{\mathrm{last},i}\|_2 + \tilde{\alpha}_i\|\mathbf{S}_{L,i}(t)-\mathbf{S}_{\mathrm{last},i}\|_2$, guaranteeing arbitrary-horizon boundedness at $\tilde{\alpha}_i = 0$ and $\tilde{\alpha}_i$-attenuated displacement over $[t_{\mathrm{last}}, 1]$ for $\tilde{\alpha}_i > 0$. \hfill$\square$

\section{Complete Per-Scene \& Multi-Horizon Quantitative Results}
\renewcommand{\arraystretch}{0.86}

\begin{figure}[htbp]
\centering
\includegraphics[width=0.96\textwidth]{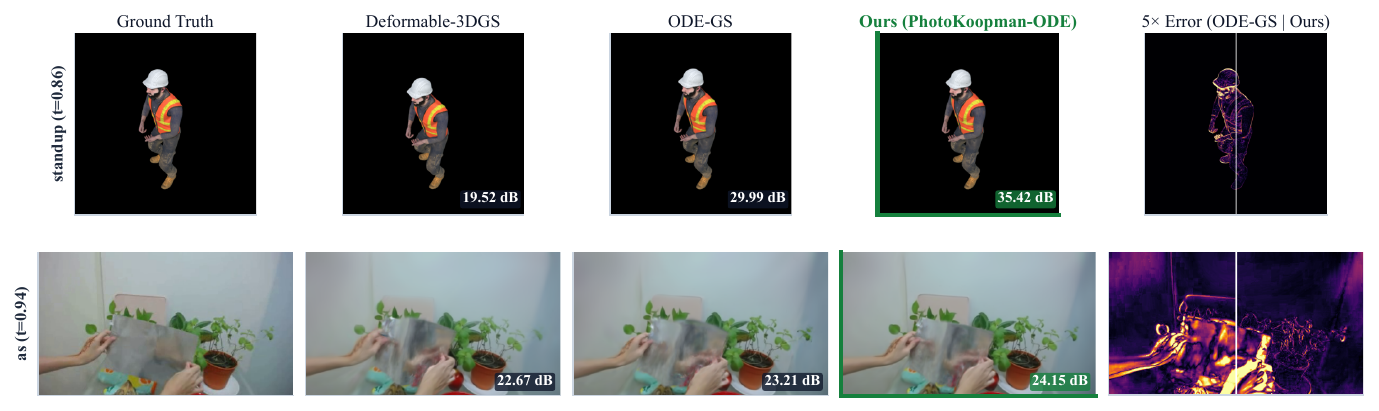}
\caption{\textbf{Supplementary qualitative comparisons on unseen future views ($t \ge 0.80$).} Additional unseen-future renders on \texttt{standup} ($t=0.86$) and specular \texttt{as} ($t=0.94$) with exact frame PSNR and $5\times$ error maps.}
\label{fig:appendix_extra}
\end{figure}

\begin{table}[htbp]
\centering
\caption{\textbf{D-NeRF (8 synthetic scenes)} per-scene PSNR ($\uparrow$), SSIM ($\uparrow$), LPIPS ($\downarrow$), and training / inference speed. On the 7-scene GaussianPrediction~\cite{zhao2024gaussianprediction} \gplink{} split: Static 24.33, D-3DGS 22.94, 4DGS 23.96, GaussianPrediction 25.12, ODE-GS 27.24, \textbf{Ours 27.88\,dB}.}
\label{tab:dnerf_per}
\resizebox{\textwidth}{!}{%
\begin{tabular}{lcccccccc}
\toprule
Scene & Static ($t_{\mathrm{last}}$) & D-3DGS \dgslink & 4DGS \fdgslink & ODE-GS \odegslink & \textbf{Ours} & $\Delta$ vs.\ ODE-GS & Ours SSIM / LPIPS & Train / FPS \\
\midrule
hellwarrior & 30.54 & 29.69 & \textbf{31.44} & 31.00 & 30.89 & -0.11 & 0.9247 / 0.0639 & 14.3\,s / 428 \\
jumpingjacks & 20.12 & 20.28 & 20.23 & \textbf{22.48} & 22.47 & -0.01 & 0.9310 / 0.0686 & 17.5\,s / 512 \\
lego & 24.52 & 22.48 & 24.66 & \textbf{26.36} & 26.25 & -0.11 & 0.9367 / 0.0372 & 15.4\,s / 248 \\
standup & 24.55 & 21.53 & 22.28 & 28.76 & \textbf{31.24} & \textbf{+2.48} & 0.9615 / 0.0203 & 15.8\,s / 468 \\
trex & 20.43 & 20.98 & 20.74 & 22.13 & \textbf{22.45} & \textbf{+0.32} & 0.9476 / 0.0420 & 21.4\,s / 454 \\
hook & 23.62 & 21.47 & 23.77 & 27.03 & \textbf{27.61} & \textbf{+0.58} & 0.9469 / 0.0250 & 15.6\,s / 371 \\
mutant & 26.50 & 24.18 & 24.58 & 32.93 & \textbf{34.27} & \textbf{+1.33} & 0.9784 / 0.0076 & 18.0\,s / 422 \\
bouncingballs & 27.39 & 29.41 & 29.15 & 25.87 & \textbf{33.56} & \textbf{+7.68} & 0.9881 / 0.0073 & 22.7\,s / 409 \\
\midrule
\textbf{Mean (8 Scenes)} & 24.71 & 23.75 & 24.61 & 27.07 & \textbf{28.59} & \textbf{+1.52} & \textbf{0.9519} / \textbf{0.0340} & \textbf{17.6\,s} / \textbf{414} \\
\bottomrule
\end{tabular}}
\end{table}

\begin{table}[htbp]
\centering
\caption{\textbf{All 14 real-world scenes across NeRF-DS (7), HyperNeRF-Interp (4), and HyperNeRF-VRIG (3)} (PSNR $\uparrow$ / LPIPS $\downarrow$, plus Ours SSIM and training / inference speed).}
\label{tab:rw_all}
\resizebox{\textwidth}{!}{%
\begin{tabular}{llccccccc}
\toprule
Suite & Scene & Static ($t_{\mathrm{last}}$) & D-3DGS \dgslink & 4DGaussians \fdgslink & ODE-GS \odegslink & \textbf{Ours (PSNR / SSIM / LPIPS)} & $\Delta$ vs.\ ODE-GS & Train / FPS \\
\midrule
\multirow{7}{*}{\rotatebox{90}{NeRF-DS}}
& as & 22.56 / 0.139 & 21.96 / 0.167 & 21.75 / 0.156 & 22.53 / 0.145 & \textbf{22.74} / 0.834 / \textbf{0.131} & \textbf{+0.20} & 18.3\,s / 494 \\
& basin & 17.59 / 0.169 & 17.27 / 0.213 & 17.15 / 0.234 & 17.66 / 0.179 & \textbf{18.21} / 0.740 / \textbf{0.152} & \textbf{+0.55} & 18.4\,s / 542 \\
& bell & 19.96 / 0.294 & 19.47 / 0.303 & \textbf{20.85} / \textbf{0.179} & 8.23 / 0.706 & 19.96 / 0.713 / 0.294 & \textbf{+11.73} & 19.0\,s / 683 \\
& cup & 21.91 / 0.131 & 21.74 / 0.136 & 21.03 / 0.156 & 21.66 / 0.135 & \textbf{22.61} / 0.846 / \textbf{0.125} & \textbf{+0.95} & 17.3\,s / 536 \\
& plate & 14.23 / 0.433 & 14.41 / 0.431 & \textbf{14.84} / \textbf{0.334} & 7.01 / 0.657 & 14.23 / 0.638 / 0.433 & \textbf{+7.22} & 16.7\,s / 729 \\
& press & 19.65 / 0.194 & 20.67 / 0.180 & \textbf{21.20} / 0.183 & 19.52 / 0.192 & 20.87 / 0.802 / \textbf{0.158} & \textbf{+1.36} & 16.7\,s / 531 \\
& sieve & 22.08 / 0.149 & 22.83 / 0.129 & \textbf{24.17} / 0.124 & 22.83 / 0.135 & 23.54 / 0.836 / \textbf{0.116} & \textbf{+0.71} & 17.4\,s / 517 \\
\multicolumn{2}{l}{\textbf{NeRF-DS Mean (7 scenes)}} & 19.71 / 0.215 & 19.76 / 0.223 & 20.14 / \textbf{0.195} & 17.06 / 0.307 & \textbf{20.31} / \textbf{0.773} / 0.201 & \textbf{+3.25} & \textbf{17.7\,s} / \textbf{576} \\
\midrule
\multirow{4}{*}{\rotatebox{90}{Interp}}
& aleks-teapot & 16.97 / 0.460 & 16.64 / 0.472 & \textbf{18.80} / \textbf{0.319} & 11.80 / 0.606 & 16.97 / 0.479 / 0.460 & \textbf{+5.17} & 32.2\,s / 398 \\
& chickchicken & 17.46 / 0.192 & 18.09 / 0.184 & 18.73 / 0.224 & 17.25 / 0.240 & \textbf{19.86} / 0.611 / \textbf{0.140} & \textbf{+2.62} & 24.4\,s / 380 \\
& cut-lemon1 & 19.54 / \textbf{0.260} & 19.40 / 0.269 & \textbf{20.17} / 0.324 & 18.74 / 0.305 & 19.25 / 0.495 / 0.265 & \textbf{+0.51} & 35.3\,s / 430 \\
& slice-banana & 17.75 / \textbf{0.319} & 17.50 / 0.357 & \textbf{18.18} / 0.326 & 16.68 / 0.387 & 17.75 / 0.426 / \textbf{0.319} & \textbf{+1.07} & 22.8\,s / 293 \\
\multicolumn{2}{l}{\textbf{HyperNeRF-Interp Mean (4 scenes)}} & 17.93 / 0.308 & 17.91 / 0.320 & \textbf{18.97} / 0.298 & 16.12 / 0.385 & 18.46 / 0.503 / \textbf{0.296} & \textbf{+2.34} & \textbf{28.7\,s} / \textbf{375} \\
\midrule
\multirow{3}{*}{\rotatebox{90}{VRIG}}
& vrig-3dprinter & 15.94 / \textbf{0.283} & \textbf{16.11} / 0.296 & 16.01 / 0.365 & 15.54 / 0.337 & 15.53 / 0.408 / 0.287 & -0.01 & 27.5\,s / 426 \\
& vrig-chicken & 17.90 / 0.252 & 18.27 / 0.225 & 18.80 / 0.264 & 16.90 / 0.338 & \textbf{19.46} / 0.541 / \textbf{0.169} & \textbf{+2.56} & 36.1\,s / 368 \\
& broom2 & 19.52 / 0.750 & 19.54 / 0.747 & \textbf{19.64} / \textbf{0.580} & 18.01 / 0.810 & 19.59 / 0.290 / 0.748 & \textbf{+1.58} & 48.8\,s / 447 \\
\midrule
\multicolumn{2}{l}{\textbf{HyperNeRF-VRIG Mean (3 scenes)}} & 17.79 / 0.428 & 17.98 / 0.423 & 18.15 / 0.403 & 16.82 / 0.495 & \textbf{18.20} / 0.413 / \textbf{0.401} & \textbf{+1.38} & \textbf{37.5\,s} / \textbf{414} \\
\bottomrule
\end{tabular}}
\end{table}

\begin{table}[htbp]
\centering
\caption{\textbf{Per-scene multi-horizon extrapolation across 60/40 ($t_{\mathrm{cut}}=0.6$), 70/30 ($0.7$), and 80/20 ($0.8$)} spanning 4 synthetic D-NeRF and 3 real-world sequences (PSNR $\uparrow$ / LPIPS $\downarrow$).}
\label{tab:app_exp5}
\small
\resizebox{\textwidth}{!}{%
\begin{tabular}{llcccccc}
\toprule
Suite & Scene & Horizon ($t_{\mathrm{cut}}$) & D-3DGS \dgslink & 4DGaussians \fdgslink & ODE-GS \odegslink & Global $2\times 2$ Schur & \textbf{PhotoKoopman-ODE} \\
\midrule
\multirow{3}{*}{D-NeRF} & \multirow{3}{*}{bouncingballs}
 & 60/40 (0.6) & 24.90 / 0.0487 & 23.84 / 0.0498 & 23.97 / 0.0497 & 25.25 / 0.0415 & \textbf{25.49} / \textbf{0.0373} \\
 & & 70/30 (0.7) & 23.67 / 0.0490 & 24.22 / 0.0437 & 25.86 / 0.0368 & \textbf{27.41} / \textbf{0.0235} & \textbf{27.41} / \textbf{0.0235} \\
 & & 80/20 (0.8) & 29.41 / 0.0152 & 29.15 / 0.0233 & 25.87 / 0.0403 & \textbf{33.56} / \textbf{0.0073} & \textbf{33.56} / \textbf{0.0073} \\
\midrule
\multirow{3}{*}{D-NeRF} & \multirow{3}{*}{mutant}
 & 60/40 (0.6) & 23.98 / 0.0528 & 23.97 / 0.0628 & 31.13 / 0.0152 & 30.88 / 0.0166 & \textbf{31.43} / \textbf{0.0134} \\
 & & 70/30 (0.7) & 23.65 / 0.0512 & 23.56 / 0.0622 & \textbf{29.56} / \textbf{0.0133} & 26.30 / 0.0287 & 29.30 / 0.0142 \\
 & & 80/20 (0.8) & 24.18 / 0.0463 & 24.58 / 0.0554 & 32.93 / \textbf{0.0075} & 33.85 / 0.0085 & \textbf{34.27} / 0.0076 \\
\midrule
\multirow{3}{*}{D-NeRF} & \multirow{3}{*}{standup}
 & 60/40 (0.6) & 20.14 / 0.1084 & 20.28 / 0.1107 & \textbf{27.51} / \textbf{0.0392} & 24.78 / 0.0507 & 26.45 / 0.0409 \\
 & & 70/30 (0.7) & 20.39 / 0.1032 & 20.72 / 0.1051 & \textbf{29.16} / 0.0299 & 27.64 / 0.0325 & 28.96 / \textbf{0.0273} \\
 & & 80/20 (0.8) & 21.53 / 0.0899 & 22.28 / 0.0886 & 28.76 / 0.0242 & 30.80 / 0.0214 & \textbf{31.24} / \textbf{0.0203} \\
\midrule
\multirow{3}{*}{D-NeRF} & \multirow{3}{*}{trex}
 & 60/40 (0.6) & \textbf{22.09} / \textbf{0.0494} & 21.76 / 0.0557 & 20.94 / 0.0636 & 21.29 / 0.0612 & 21.29 / 0.0612 \\
 & & 70/30 (0.7) & \textbf{20.30} / \textbf{0.0589} & 19.72 / 0.0840 & 19.73 / 0.0691 & 19.80 / 0.0701 & 19.80 / 0.0701 \\
 & & 80/20 (0.8) & 20.98 / 0.0450 & 20.74 / 0.0586 & 22.13 / 0.0434 & \textbf{22.45} / \textbf{0.0420} & \textbf{22.45} / \textbf{0.0420} \\
\midrule
\multirow{3}{*}{NeRF-DS} & \multirow{3}{*}{as}
 & 60/40 (0.6) & 21.81 / 0.1721 & \textbf{22.18} / \textbf{0.1527} & 18.93 / 0.2875 & 20.66 / 0.1916 & 20.66 / 0.1916 \\
 & & 70/30 (0.7) & 22.52 / 0.1507 & \textbf{22.66} / \textbf{0.1314} & 21.66 / 0.1952 & 22.23 / 0.1433 & 22.23 / 0.1433 \\
 & & 80/20 (0.8) & 21.96 / 0.1670 & 21.75 / 0.1560 & 22.53 / 0.1450 & \textbf{22.74} / \textbf{0.1310} & \textbf{22.74} / \textbf{0.1310} \\
\midrule
\multirow{3}{*}{Interp} & \multirow{3}{*}{chickchicken}
 & 60/40 (0.6) & 17.14 / 0.2334 & 17.95 / 0.2381 & 13.14 / 0.5347 & \textbf{18.43} / \textbf{0.1798} & \textbf{18.43} / \textbf{0.1798} \\
 & & 70/30 (0.7) & 17.74 / 0.2108 & 18.18 / 0.2435 & 16.40 / 0.3220 & \textbf{19.14} / \textbf{0.1649} & \textbf{19.14} / \textbf{0.1649} \\
 & & 80/20 (0.8) & 18.09 / 0.1840 & 18.73 / 0.2240 & 17.25 / 0.2400 & \textbf{19.86} / \textbf{0.1395} & \textbf{19.86} / \textbf{0.1395} \\
\midrule
\multirow{3}{*}{VRIG} & \multirow{3}{*}{vrig-chicken}
 & 60/40 (0.6) & 17.78 / 0.2325 & \textbf{18.57} / 0.2649 & 14.13 / 0.5299 & 18.08 / \textbf{0.1990} & 18.08 / \textbf{0.1990} \\
 & & 70/30 (0.7) & 18.18 / 0.2173 & 18.50 / 0.2683 & 16.05 / 0.3985 & \textbf{18.90} / \textbf{0.1747} & \textbf{18.90} / \textbf{0.1747} \\
 & & 80/20 (0.8) & 18.27 / 0.2250 & 18.80 / 0.2640 & 16.90 / 0.3380 & \textbf{19.46} / \textbf{0.1692} & \textbf{19.46} / \textbf{0.1692} \\
\bottomrule
\end{tabular}}
\end{table}

\section{Experimental Protocol \& Supplementary Analysis}

We summarize the unified evaluation settings shared across all experiments:
\begin{enumerate}\setlength{\itemsep}{2pt}
\item Temporal splits: Primary experiments partition normalized timestamps at $t_{\mathrm{cut}} = 0.8$ ($t < 0.8$ observed history, $t \ge 0.8$ unseen future evaluation). Multi-horizon tests extend the unseen future window to $t_{\mathrm{cut}} = 0.7$ (70/30) and $t_{\mathrm{cut}} = 0.6$ (60/40).
\item Camera pose evaluation: Novel-view forecasting is evaluated both under standard benchmark camera trajectories~\cite{wang2026odegs,zhao2024gaussianprediction} and under prefix-estimated camera geometry reconstructed solely from historical frames ($t < 0.8$, Table~\ref{tab:prefix_pose}).
\item Evaluation metrics: Novel-view rendering is measured via PSNR ($\uparrow$), SSIM ($\uparrow$), and LPIPS ($\downarrow$); moving-foreground accuracy is measured by Dyn-PSNR ($\uparrow$) and 3D trajectory RMSE, final-frame drift, and rotation error ($\downarrow$) relative to full-sequence reference trajectories. Runtime efficiency is reported via dynamical training time and online inference FPS.
\item Dual-branch inference throughput: Evaluating both the global Schur branch and sparse control-node ODE jointly yields 400.1\,FPS (2.68\,ms/frame) across all 22 scenes, 331.0\,FPS (3.18\,ms/frame; 252.1$\times$ faster than ODE-GS and 1.15$\times$ faster than 4DGaussians) on the 4-scene real-world benchmark, and 406.4\,FPS (2.56\,ms/frame) on D-NeRF.
\end{enumerate}

\begin{table}[htbp]
\centering
\caption{\textbf{Prefix-estimated camera pose evaluation} on real-world sequences (\texttt{chickchicken} and \texttt{as}), with camera geometry estimated from historical frames ($t < 0.8$).}
\label{tab:prefix_pose}
\small
\resizebox{0.90\textwidth}{!}{%
\begin{tabular}{lcccccc}
\toprule
 & \multicolumn{3}{c}{\texttt{chickchicken} (HyperNeRF-Interp)} & \multicolumn{3}{c}{\texttt{as} (NeRF-DS)} \\
\cmidrule(lr){2-4} \cmidrule(lr){5-7}
Method & PSNR$\uparrow$ & SSIM$\uparrow$ & LPIPS$\downarrow$ & PSNR$\uparrow$ & SSIM$\uparrow$ & LPIPS$\downarrow$ \\
\midrule
Deformable-3DGS \dgslink & 19.67 & 0.764 & 0.128 & 21.39 & 0.792 & 0.172 \\
ODE-GS \odegslink & 14.34 & 0.240 & 0.428 & 22.18 & 0.799 & 0.149 \\
Global $2\times 2$ Schur (Ours) & \textbf{22.36} & \textbf{0.804} & \textbf{0.085} & \textbf{22.33} & \textbf{0.807} & \textbf{0.141} \\
\textbf{PhotoKoopman-ODE (Dual-Scale, Ours)} & \textbf{22.36} & \textbf{0.804} & \textbf{0.085} & \textbf{22.33} & \textbf{0.807} & \textbf{0.141} \\
\bottomrule
\end{tabular}}
\end{table}

\endgroup
\end{document}